\documentclass[11pt]{article}

\usepackage[margin=1in]{geometry}
\usepackage[T1]{fontenc}
\usepackage[utf8]{inputenc}

\usepackage{lmodern}
\usepackage{microtype}

\usepackage{amsmath, amssymb, amsthm}
\usepackage{graphicx}
\usepackage{booktabs}
\usepackage{enumitem}
\usepackage{xcolor}
\usepackage{hyperref}
\usepackage{authblk}
\usepackage{placeins}
\usepackage{float}
\usepackage{array}
\usepackage{url}

\hypersetup{
    colorlinks=true,
    linkcolor=blue,
    citecolor=blue,
    urlcolor=blue
}

\theoremstyle{definition}

\title{{\bf A Massive Crossover Approach for Evolutionary Optimization of Generative Models}}

\author{
Yidi Ke\textsuperscript{*},
Dmytro Velychko\textsuperscript{\dag},
J\"org L\"ucke\textsuperscript{*}\\
\small * Research Group AI, Department of Computer Science, University of Innsbruck, Austria\\
\small \texttt{firstname.lastname@uibk.ac.at}\\
\small \dag\ Machine Learning Lab, Department of Medical Physics and Acoustics, Carl von Ossietzky Universit\"at Oldenburg, Germany\\
\small \texttt{firstname.lastname@uni-oldenburg.de}
}

\begin{document}
\date{}
\maketitle

\begin{abstract}
\noindent{}We study crossover operators for evolutionary variational optimization (EVO). The EVO approach combines variational optimization techniques and evolutionary algorithms in a principled way. EVO has been shown to be very effective and competitive for the, in general, very challenging optimization of generative models with discrete latents. While crossover operators are in general a very important part of evolutionary strategies, EVO could, so far, not profit much from crossover operations. In contrast to more standard crossover operators, we here show that a novel type of crossover operator that uses information of the whole population can significantly boost the performance of EVO. We provide a prove of concept using an elementary generative model (Binary Sparse Coding, BSC). We compare the novel {\em massive crossover EVO} (MC-EVO) to different alternative optimization methods for BSC including full EM and standard EVO with or without the classic single-point crossover operation. Using different datasets and settings, we show that the already very strong baseline of standard EVO is significantly further improved. The novel crossover approach makes EVO a more complete evolutionary algorithm as crossover is (in comparison with other optimization approaches) commonly regarded as the most distinguishing feature of evolutionary algorithms. 
\end{abstract}

\section{Introduction}
Evolutionary algorithms (EAs) are population-based stochastic optimization methods that typically conduct selection, mutation, and crossover (i.e., recombination) operations \cite{holland1973genetic,holland1992adaptation}. 
Owing to their derivative-free search mechanism and flexible representation of candidate solutions, EAs have been widely applied to optimization problems where gradient information is unavailable or noisy \cite{drefs2022evolutionary, cui2018evolutionary, an2025efficient}. 
Generative modelling often requires optimizing non-convex and multi-modal objective surfaces, for which evolutionary approaches are particularly well suited.
This advantage is especially pronounced when modelling discrete latent variables.
While gradient-based approaches frequently rely on continuous relaxations like the Gumbel-Softmax trick \cite{jang2017categorical} to bypass non-differentiability, these approximations can become numerically unstable at low temperatures and introduce bias into gradient estimates with respect to the original discrete objective \cite{maddison2017concrete,andriyash2018improved,potapczynski2020invertible,shekhovtsov2023cold}.\\

In order to leverage the strengths of EA-based approaches for machine learning models with discrete latents, EAs have been integrated with variational approximations. The integration is made possible if the family of truncated distributions is used for variational optimization \cite{lucke2008maximal,lucke2010expectation}. Truncated distributions focus the posterior mass on relevant discrete states, and these discrete states can then be treated as genomes for evolutionary optimization. The resulting approach, Evolutionary Variational Optimization (EVO) \cite{drefs2022evolutionary}, has been applied to different generative models \cite{mousavi2023generic, mousavi2025linear} including models with deep neural networks (DNNs) as integral parts \cite{drefs2022direct,boukun2024blind}.
EVO has been shown to be both computationally efficient and effective in finding high-quality solutions.
Effectively optimized generative model then translated to competitive performances in downstream tasks such as denoising and inpainting \cite{drefs2022evolutionary,boukun2024blind}.\\

However, the EVO approach, so far, either does not use crossover for efficiency reasons, or recruits a standard single-point crossover operator in its evolutionary part \cite{drefs2022evolutionary}. 
Single-point crossover selects a single position in two parent genomes and exchanges the segments following that position, operates segment-based and limited local information recombination.
That is, EVO's current crossover operator may not explore the high-dimensional search space sufficiently to escape local optima effectively, potentially leading to premature convergence of the optimization process.
Meanwhile, the use of single-point crossover in EVO has not been observed to provide significant performance benefits in practice, which again suggests the suboptimality of the current crossover in maintaining population diversity and promoting global exploration.\\

Such single-point crossover operations have been primarily used in early genetic algorithms (GAs) \cite{de1975analysis,holland1992adaptation}. 
As a generalization, multi-point crossover increases the number of possible recombinations while still preserving contiguous chromosome segments. 
Uniform crossover \cite{syswerda1989uniform} marked a further step in this progression by abandoning positional crossover points and operating pairwise information exchange at all gene positions, thereby increasing exploratory power but also weakening the preservation of linked gene structures.
This line of development was subsequently extended from pairwise recombination to multi-parent uniform-like recombination, in which each offspring gene may be inherited from one among several parents. At the extreme end of this trend are population-based probabilistic methods such as Population-Based Incremental Learning (PBIL) \cite{baluja1994population} and the compact GA (cGA) \cite{harik2002compact}, which can be interpreted as replacing explicit crossover by a probabilistic model of the population where each gene position is represented by its marginal distribution.
While these methods offer a highly compact representation of the population, they model only first-order statistics and therefore ignore dependencies among genes. This limitation motivated the development of estimation-of-distribution algorithms (EDAs) such as the Extended Compact GA (ECGA) \cite{harik2006linkage} and the Bayesian Optimization Algorithm (BOA) \cite{pelikan2005bayesian} which leverage probabilistic tools to explicitly model dependencies and other rich structures of the population.\\

In contrast to the above mentioned EDA-style algorithms, the proposed crossover operator in this work remains within the standard GA framework while aiming to exploit information from population statistics without discarding dependencies present in the population. We propose to use a new crossover approach termed \textit{massive crossover} in the existing EVO framework. The massive crossover operator is designed to drastically scale up the recombination mechanics, thereby promoting significantly broader exploration across the discrete latent state landscape. Meanwhile, massive crossover does not fall into the order-one pool when combined with truncated posterior approximation, since correlations between gene units are not excluded. Using an elementary multi-cause generative model with discrete latents, binary sparse coding (BSC) \cite{henniges2010binary}, we show through multiple numerical experiments that incorporating the massive crossover operator into EVO yields substantial improvements.

\section{Preliminaries}
Let $\vec{y} \in \mathbb{R}^D$ denote an observed data point and $\vec{s} \in \{0,1\}^H$ denote a vector of binary latent variables comprising $H$ binary latent units. A probabilistic generative model defines a joint distribution $p_\theta(\vec{y}, \vec{s}) = p_\theta(\vec{y} \mid \vec{s}) p_\theta(\vec{s})$ that describes the generative process in which the latent variables $\vec{s}$ gives rise to the observed data $\vec{y}$. Here, $\theta$ denotes the model parameters, $p_\theta(\vec{s})$ is the prior distribution over the latent variables and $p_\theta(\vec{y} \mid \vec{s})$ is the likelihood function.\\

A common objective for model optimization is the data log-likelihood (LL), $\log p_\theta(\vec{y}) = \log \sum_{\vec{s}} p_\theta(\vec{y}, \vec{s})$. As a common practice\cite{saul1995exploiting,neal1998view}, we used the Expectation-Maximization (EM) algorithm which iteratively maximizes a lower bound on LL, commonly referred to as the free energy or Evidence Lower Bound (ELBO). 
The EM algorithm alternates between two steps: the E-step that infers the latent variables given the observables and the M-step that updates the model parameters $\theta$.
For binary latent variables, however, E-step inference involves marginalizing over all $2^H$ possible latent configurations, which quickly becomes computationally intractable as the latent dimensionality increases. Thus, we employed variational EM, which leverages a variational posterior to approximate the intractable true posterior $p_\theta(\vec{s} \mid \vec{y}^{(n)})$.
Given a dataset $\mathcal{Y} = \{\vec{y}^{(n)}\}_{n=1}^N$ of $N$ independent data points, the ELBO is defined as:
\begin{equation}
    \mathcal{F}(q,\theta) = \sum_{n=1}^{N}\mathbb{E}_{q^{(n)}(\vec{s})} \left[ \log p_\theta(\vec{y}^{(n)}, \vec{s}) \right]-\sum_{n=1}^{N}\mathbb{E}_{q^{(n)}(\vec{s})}\left[\log q^{(n)}(\vec{s})\right],
\end{equation}
where $q^{(n)}(\vec{s})$ denotes the variational posterior.\\

Due to the discrete nature of the latent space, conventional gradient-based optimization methods are not directly applicable to optimize $q^{(n)}(\vec{s})$ in the variational E-step. A common workaround is to use continuous relaxations, such as the Gumbel-Softmax trick\cite{jang2017categorical}, to substitute discrete variables with their continuous approximations. However, these relaxations can introduce optimization bias and can lead to numerical instability particularly when the relaxed distributions are pushed toward true discreteness\cite{maddison2017concrete,andriyash2018improved,potapczynski2020invertible,shekhovtsov2023cold}. 
This motivates the development of methods that directly optimize variational distributions over discrete latent variables without relying on continuous relaxations.\\

EVO addresses this challenge by forming the variational E-step as a population-based evolutionary search. For each data point $\vec{y}^{(n)}$ EVO employs a truncated variational distribution defined (see e.g., \cite{lucke2010expectation,shelton2017gp,drefs2022evolutionary}) as 
\begin{equation} 
    q_\theta^{(n)}(\vec{s}) := \frac{p_\theta(\vec{s}|\vec{y}^{(n)})}{\sum_{\vec{s}^{\;\prime}\in \mathcal{K}^{(n)}}  p_\theta(\vec{s}^{\;\prime}|\vec{y}^{(n)})}\delta(\vec{s}\in \mathcal{K}^{(n)}),
\end{equation} 
where $\mathcal{K}^{(n)} \in \{0,1\}^{M \times H}$ is a state matrix containing $M$ candidate latent configurations ($M \ll 2^H$) corresponding to data point $\vec{y}^{(n)}$. 
During the evolutionary E-step, selection, crossover and mutation operations are first applied to the existing states explore the discrete state space and generate new candidate states. Then, for each data point the truncated state set $\mathcal{K}^{(n)}$ is updated by retaining the top $M$ latent states $\vec{s}$ with the highest joint probabilities $p_\theta(\vec{s}, \vec{y}^{(n)})$. \\

The EVO approach has been shown to be efficient, scalable and generally applicable \cite{drefs2022evolutionary,mousavi2023generic,mousavi2025linear,drefs2022direct,boukun2024blind,salwig2024zero}. In particular, discrete latent models incorporating EVO have achieved competitive performance on established benchmarks including image and audio denoising and inpainting tasks (e.g., \cite{drefs2022evolutionary,boukun2024blind}). In this work, we aim to improve EVO's primary state-space exploration engine, i.e., the crossover operator. Enhancing the crossover operator could further improve EVO's effectiveness as a general-purpose inference framework for discrete latent variable models.
\section{Massive Crossover Evolutionary Variational Optimization}
We propose to replace the simplest single-point pairwise crossover operator in the evolutionary part of EVO with a novel massive crossover operator which conducts bit-wise randomised recombination among the entire population.
This recombination works as follows: for each data point $\vec{y}^{(n)}$ we shuffle the columns of state matrix $\mathcal{K}^{(n)} \in \{0, 1\}^{M\times H}$ using independent permutations for each latent unit, thereby preserving the marginal probabilities of each latent unit. 
That is, for any latent unit $h$ we have $\sum_{j=1}^{M} \mathcal{K}^{(n)}_{jh} = \sum_{j=1}^{M} \mathcal{K'}^{(n)}_{jh}$ where $\mathcal{K'}^{(n)}$ denotes the shuffled state matrix  in which pairwise as well as higher-order correlations between latent units are vastly disrupted. 
In fact, the shuffling operation eventually induces decorrelation among the latent representations, thus we hereafter refer to the variant of EVO that infers using exclusively shuffled state matrices $\mathcal{K'} = \{\mathcal{K'}^{(n)}\}_{n=1,\dots,N}$ as uncorrelated EVO (UEVO).\\

Compared with single-point crossover, the shuffling operation primarily enhances exploration during state-space search to the extent allowed by the marginal probabilities of the latent units.
However, vast disruption of latent correlations could meanwhile lead to suboptimality in inference and learning. Motivated by the respective limitations of EVO and UEVO, we propose MC-EVO which preserves essential correlation structures while retaining the exploratory advantages of the shuffling operator. Precisely, MC-EVO selects and retains $M$ states from the combined set of $\mathcal{K}^{(n)} \cup \mathcal{K'}^{(n)}$ in the evolutionary E-step.\\

Following the numerical experiments in \cite{drefs2022evolutionary}, we chose the Binary Sparse Coding (BSC) model \cite{haft2004generative,henniges2010binary}, an elementary multiple-cause model with binary latent variables, to further evaluate the performance of MC-EVO and UEVO as variational inference methods. 
Formally, the BSC generative model is defined as 
\begin{equation}
p_{\theta}(\vec{s})= \prod^{H}_{h=1}\mathcal{B}(s_h;\pi_h), \;\;\;\; 
p_{\theta}(\vec{y}|\vec{s})=\mathcal{N}(\vec{y};\boldsymbol{W}\vec{s},\sigma^2\mathbf{1}),
\end{equation}
where $\mathcal{B}(s_h;\pi_h)$ denotes a Bernoulli distribution, with $\pi_h$ representing the activation probability of the $h$-th hidden unit and $s_h$ denoting the corresponding element of the binary latent vector $\vec{s}$. $\boldsymbol{W}\in\mathbb{R}^{D \times H}$ denotes the weight matrix whose columns constitute the generative fields and $\sigma^2$ denotes the observation-noise variance. The prior probability $p_{\theta}(\vec{s})$ represents how often certain latent state $\vec{s}$ occurs while the likelihood $p_{\theta}(\vec{y}|\vec{s})$ models the observation as Gaussian-distributed around the linear transformation of the latent state $\boldsymbol{W}\vec{s}$. 

\section{Experiments}
For numerical experiments, we first validated the MC-EVO and UEVO in a controlled, simulated setting using the standard bars test \cite{foldiak1990forming,lucke2008maximal,drefs2022evolutionary} and then applied them on a larger scale setting with real-world dataset. Finally, we examined the performance of MC-EVO and UEVO on standard denoising benchmarks. 
\subsection{Ground-Truth Data: The Bars Test}
To start with, we used the bars test as a standard setup for validating our approaches. We used a dictionary of $H=10$ components, yielding 5 vertical and 5 horizontal bars and $D=25$ input dimensions. The bar amplitude and the background were set as 5 and 0, respectively. We added Gaussian noise of scale $(\sigma^\text{gen})^2=1$ and set $\pi_h^\text{gen}=2/H$ as the average probability of each individual latent unit $h$ being activated.\\

We aim to compare the proposed methods, MC-EVO and UEVO, with the standard EVO using single-point crossover and standard EVO without crossover, which we refer to as EVO (single-point crossover) (EVO-sp) and EVO (no crossover) (EVO-nc), respectively. For each setting, we generated 30 datasets, each containing $n=5{,}000$ samples. 
In all experiments, the columns of the initial weight matrix $W^{\text{init}}$ were initialized using the mean of the generated data points, and the noise variance $(\sigma^{\text{init}})^2$ was set to their variance. The prior activation probabilities were initialized as $\pi_h^{\text{init}}=\frac{1}{H}$ for all latent unit $h$. 
Regarding the evolutionary configurations, we used ‘fitparents', which selects parents based on their fitness, and sparse bitflip mutation with an average bitflip probability of $2/H$ (see \cite{drefs2022evolutionary} for further details). Furthermore, the number of candidate proposal samples in the evolutionary E-step was kept constant across all four settings. We set the truncated size to $M=20$ and set the evolutionary parameters of each setting following \autoref{hyperparam_evos} to maintain a fixed proposal sample size of $M'=60$ in all settings. All the bars test experiments are trained for 300 epochs to ensure convergence.\\

\begin{figure}
    \centering
     \includegraphics[width=0.9\textwidth]{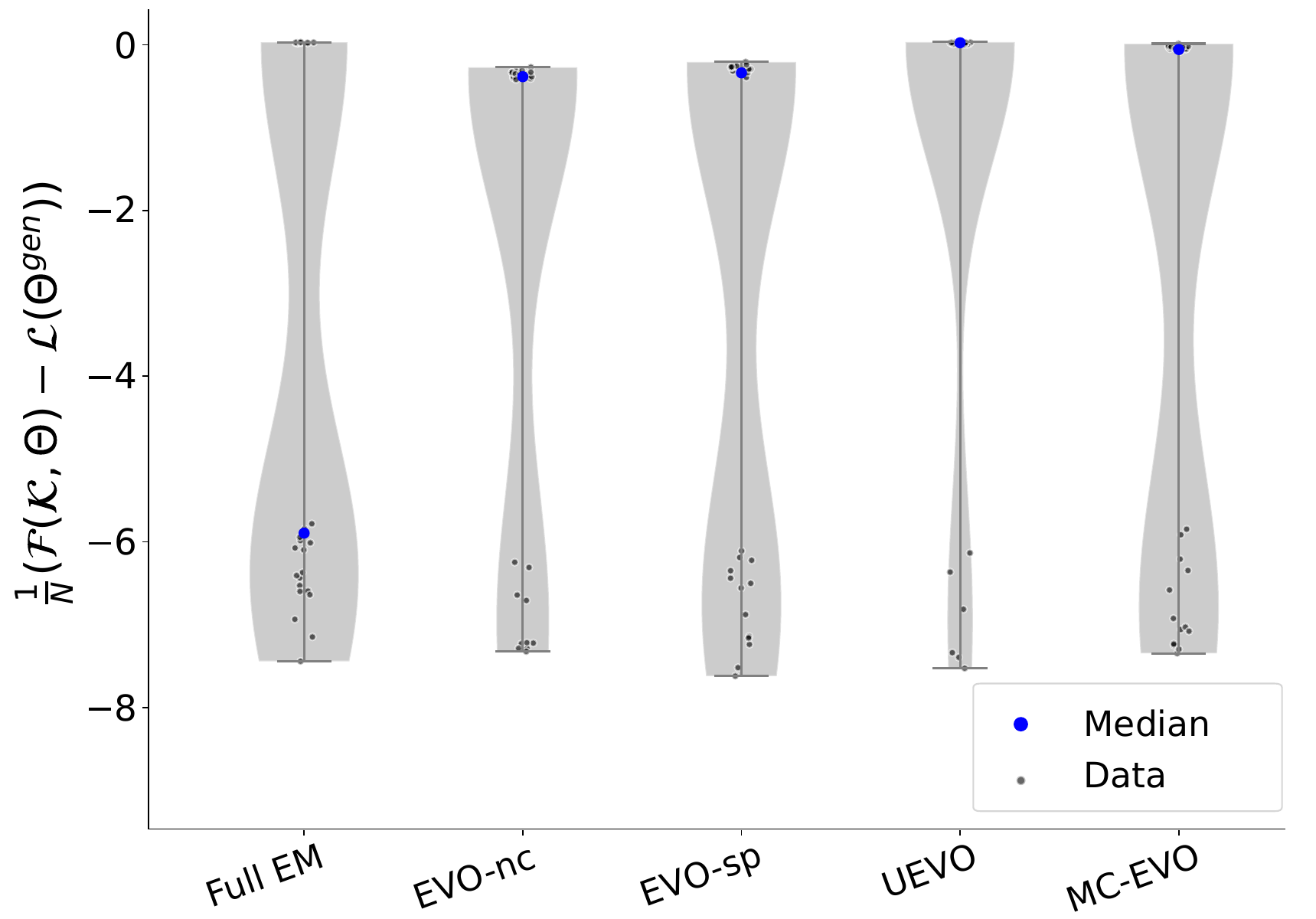}
     \caption{ 
    Violin plots of final relative free energies obtained by full EM, EVO-nc, EVO-sp, UEVO and MC-EVO for BSC over 30 runs of bars test. Blue dots denotes median values of relative ELBO under different settings. 
     }
     \label{ll_diff}
 \end{figure}

\autoref{ll_diff} displays the differences between the converged ELBO values and ground-truth log-likelihood across 30 runs achieved by full EM, EVO-nc, EVO-sp, UEVO and MC-EVO. Overall, UEVO achieves the highest median value of ELBO, followed by MC-EVO. Notably, in more than half of the runs, learning with full-EM results in relatively poor local optima. All EVO-based methods considered here improve upon this result, with UEVO exhibiting the fewest runs trapped in poor local optima. In summary, these results demonstrate that incorporating the shuffling operator into the EVO framework can significantly enhance performance by helping the model escape poor local optima.
Additionally, \autoref{bars_conv} in \autoref{barstest_results} illustrates the convergence of the ELBO and model parameters during an example run of the bars test using UEVO and MC-EVO.

\subsection{Natural scene statistics learning}
Next, we evaluated the performance of MC-EVO and UEVO on real-world data by using them as inference methods for BSC in learning natural scene statistics. Following standard practice \cite{olshausen1997sparse,bell1997independent,drefs2022evolutionary}, we used pre-whitened natural image patches as training data. Specifically, we randomly extracted $N = 100{,}000$ patches of size $16\times16$ pixels from a standard natural image dataset \cite{van1998independent} and applied zero-phase component analysis (ZCA) whitening \cite{bell1997independent} to the extracted patches. We modelled a population of $H=300$ latent units, resulting in a slightly overcomplete representation (approximately $1.17$-fold overcomplete). Furthermore, we set the truncation size to $M = 100$ and configured the evolutionary parameters according to \autoref{hyperparam_evos} to maintain a constant proposal sample size of $M' = 200$ across all settings.\\

\begin{figure}
    \centering
     \includegraphics[width=\textwidth]{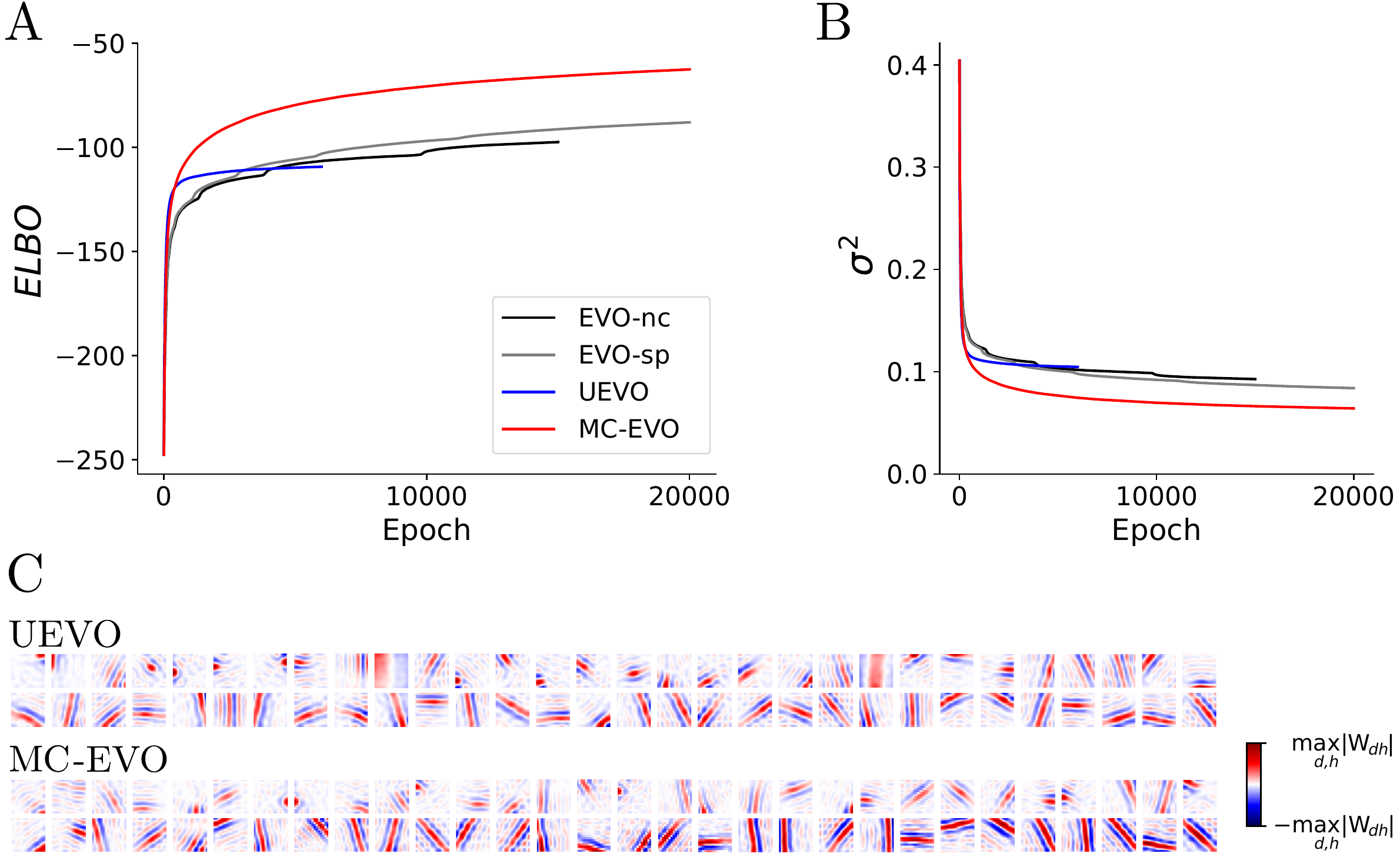}
     \caption{ 
    Comparison of model convergence when training on natural image patches. We compare the evolution of the ELBO (A) and the model variance $\sigma^2$ (B) across the four settings. (C) GFs of every fifth latent unit sorted in descending order by their prior probabilities.
     }
     \label{natim_convergence}
 \end{figure}

As illustrated in \autoref{natim_convergence}A, MC-EVO achieves a substantial improvement in the ELBO and meanwhile a significant reduction in the learned model variance (\autoref{natim_convergence}B). 
UEVO demonstrates the most rapid early-stage ELBO growth across all settings yet plateaus quickly following this initial rise. 
\autoref{natim_convergence}C displays the generative fields (GFs) learned using MC-EVO and UEVO. The GFs corresponds to every fifth latent unit after sorting all $H=300$ latent units in descending order of their activation probabilities $\pi_h$. Notably, GFs learned by MC-EVO exhibit more varied amplitudes, with lower amplitudes corresponding to higher $\pi_h$ , whereas UEVO results in GFs with similar amplitudes across the dictionary. Finally, \autoref{compare3} provides a quantitative comparison of held-out ELBO, latent crowdedness, and learned model variance. MC-EVO yields the least sparse latent representations among the four configurations, with an average of 14.62 active latent units per input—approximately twice that of UEVO.\\

\begin{figure}
    \centering
     \includegraphics[width=\textwidth]{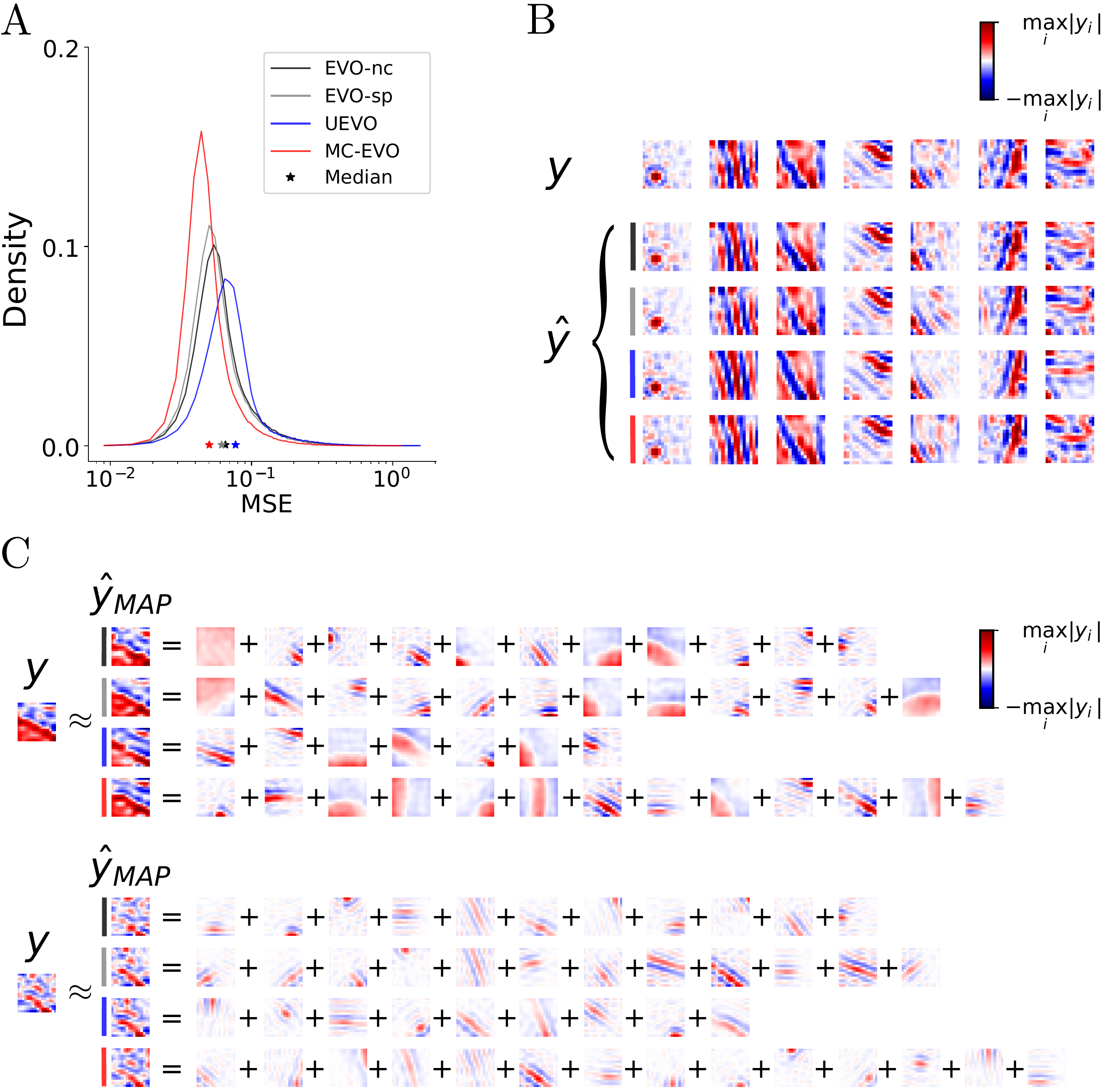}
     \caption{ 
    Comparison of natural image patch reconstruction quality achieved by EVO-nc, EVO-sp, UEVO and MC-EVO for BSC. Color coding: EVO-nc — black; EVO-sp — gray; UEVO — blue; MC-EVO — red.
    (A) Histograms of the MSE for MAP reconstructions, computed over $N=100,000$ input patches using a bin size of $5 \times 10^{-3}$. Stars indicate median values.
    (B) Representative full reconstructions across the four settings. The top row displays seven input patches $\vec{y}$, followed by their corresponding full reconstructions $\hat{\vec{y}}$ (rows 2-5). Coloured vertical bars preceding each row indicate the respective method (top to bottom: black, gray, blue, red).
    (C) MAP reconstructions $\hat{\vec{y}}_\mathrm{MAP}$ of two example image patches, shown alongside the used building blocks (i.e., GFs). Similarly, the corresponding evolutionary E-step method is indicated by the color of the vertical bar preceding each reconstructed patch (from top to bottom: black, gray, blue, red). 
     }
     \label{recon_hist}
 \end{figure}

We further investigated the data reconstruction quality achieved by the considered methods. To do so, we computed the mean squared error (MSE) between each input data point $\vec{y}^{(n)}$ and its Maximum A Posteriori (MAP) reconstruction achieved by the four considered EVO settings. The MAP reconstruction is computed as
\begin{equation}
    \hat{\vec{y}}^{(n)}_{\mathrm{MAP}} = \mathbf{W} \cdot \arg\max_{\vec{s}} q^{(n)}(\vec{s}).
\end{equation}
\autoref{recon_hist}A shows the distributions of the MSE values. Overall, MC-EVO achieves the lowest MAP reconstruction error, followed by EVO-sp and EVO-nc, while UEVO yields the highest error. \autoref{recon_hist}C showcases MAP reconstructions of two training image patches obtained by EVO-nc, EVO-sp, UEVO and MC-EVO, alongside their corresponding building blocks (i.e., the GFs of active latents). The coloured bars in front of the reconstructed patches indicate the corresponding inference method. For both example patches, MC-EVO uses the largest number of GFs for reconstruction while UEVO uses the fewest. This observation is consistent with the latent crowdedness result reported in \autoref{compare3}. Additionally, \autoref{recon_hist}B displays seven randomly selected training patches (top row) and their full reconstructions $\hat{\vec{y}}$, computed as $\hat{\vec{y}}^{(n)}=\mathbf{W} \cdot \langle \vec{s} \rangle_{q^{(n)}(\vec{s})}$ where $\langle\vec{s}\rangle_{q^{(n)}(\vec{s})}$ denotes the expected latent variable under the truncated variational posterior $q^{(n)}(\vec{s})$.\\
 \begin{table}[h!]
    \centering
    \begin{tabular}{lcccc}
        \cline{1-5}
                                    & EVO-nc               & EVO-sp               & UEVO              & MC-EVO              \\ \cline{1-5}
        Test ELBO  & $ -113.82$ & $-108.58$ & $-108.84$ & $\mathbf{-92.31}$ \\
        Crowdedness($\sum_h \pi_h$)                 & $9.86$ & $10.95$ & $\mathbf{7.78}$ & $14.62$ \\
        Variance ($\sigma^2$)       & $0.092$ & $0.084$ & $0.10$ & $\mathbf{0.064}$ \\ \cline{1-5}
    \end{tabular}
    \caption{Comparison of BSC model performance in natural scene statistics learning when using EVO-nc, EVO-sp, MC-EVO and UEVO. The table summarizes the held-out $\text{ELBO}$, average number of active units per input, and learned model variance $\sigma^2$ for each setting. 
    }
    \label{compare3}
\end{table}

\subsection{Image denoising}
Finally, we evaluate the performance of MC-EVO and UEVO for BSC on a popular benchmark, image denoising. We first corrupted images by adding white Gaussian noise with a standard deviation of $\sigma$ = 25 on clean images, and then cut image patches by moving a sliding window of patch size $P_x \times P_y$ over the noisy image. For an image of size $\mathcal{H} \times \mathcal{W}$ the total number of patches is $N=(\mathcal{W}-P_x+1)\times (\mathcal{H}-P_y+1)$. Following \cite{drefs2022evolutionary}, we set $P_x=P_y=8$, which results in $N=62,001$ training patches for images “Peppers” and “House” and $N=255,025$ for images “Barbara” and “Lena”.

Then we applied EVO-nc, EVO-sp, UEVO and MC-EVO to BSC for image denoising, using an observation dimension of $D=P_x \times P_y=64$ and a latent dimension of $H=256$. The evolutionary parameters used are summarized in \autoref{hyperparam_evos}.
After learning, the denoised pixel values were estimated following the same protocol as in \cite{drefs2022evolutionary} by first repeatedly estimating same pixel based on various overlapping patches that shared the same pixel and then computing the weighted average of the different values of the same pixel (for details see \cite{drefs2022evolutionary}). Finally, we evaluated how well the proposed EVO variants for BSC could denoise a given image by computing the standard peak-signal-to-noise ratio (PSNR) of the denoised images.

\begin{figure}[H]
    \centering
     \includegraphics[width=\textwidth]{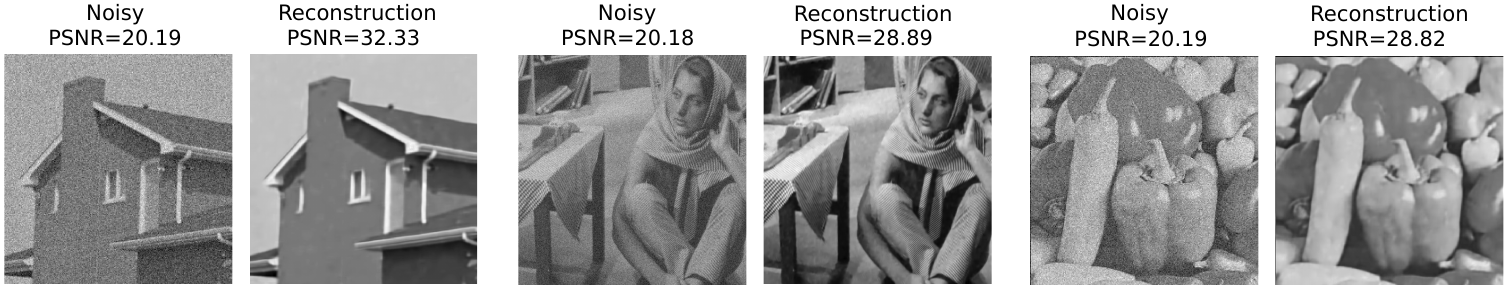}
     \caption{Noisy images of “House”, “Peppers” and “Barbara” and the corresponding reconstructions denoised using MC-EVO for BSC.}
     \label{denoised}
 \end{figure}

\autoref{PSNR} reports the PSNR values achieved by the considered approaches on “Barbara”, “Peppers”, “House” and “Lena”. Overall, MC-EVO achieves the highest average PSNR across five runs on three of the four images, obtaining 28.83 dB for “Barbara”, 31.99 dB for “House”, and 31.08 dB for “Lena”. For “Peppers”, EVO-nc achieves the highest averaged PSNR of 28.60 dB, while MC-EVO and EVO-sp obtain comparable values of 28.30 dB and 28.20 dB, respectively. Across all four images, UEVO consistently results in the lowest PSNR values. 
Overall, compared with the single-point crossover that the standard EVO uses, the proposed massive crossover operator appeared to give rise to competitive denoising performance across the considered images. \autoref{denoised} shows the noisy images and their corresponding denoised versions obtained by MC-EVO for “House”,  “Barbara” and “Peppers”.
\begin{table}[htbp]
    \centering
    \resizebox{0.7\textwidth}{!}{%
        \begin{tabular}{lllll}
\hline
              & Barbara        & Peppers        & House          & Lena           \\ \hline
EVO-nc      & $\underline{28.63}\;\textcolor{gray}{\pm 0.23}$          & $\textbf{28.60}\textcolor{gray}{\pm 0.40}$          & $30.93\;\textcolor{gray}{\pm 2.26}$ & $30.92\;\textcolor{gray}{\pm 0.19}$          \\
EVO-sp      & $28.46\;\textcolor{gray}{\pm 0.61}$          & $28.20\;\textcolor{gray}{\pm 1.03}$          & $\underline{31.10}\;\textcolor{gray}{\pm 2.17}$          & $\underline{31.06}\;\textcolor{gray}{\pm 0.06}$          \\
UEVO          & $24.00\;\textcolor{gray}{\pm 0.19}$          & $24.43\;\textcolor{gray}{\pm 0.30}$          & $27.28\;\textcolor{gray}{\pm 0.15}$          & $27.59\;\textcolor{gray}{\pm 0.24}$          \\
MC-EVO        & $\textbf{28.83}\textcolor{gray}{\pm 0.08}$ & $\underline{28.30}\;\textcolor{gray}{\pm 0.73}$ & $\textbf{31.99}\textcolor{gray}{\pm 0.25}$          & $\textbf{31.08}\textcolor{gray}{\pm 0.06}$ \\ \hline
        \end{tabular}
    }
    \caption{Denoising results on “Barbara”, “Peppers”, “House” and “Lena” in terms of PSNR values averaged over five runs for each setting and each image. For each image the highest PSNR value is marked bold and the second highest PSNR value is underlined.}
    \label{PSNR}
\end{table}

\section{Discussion}
We have here studied massive crossover operators for hybrid evolutionary and variational optimization algorithm for probabilistic generative models.
In the study we, first, introduced the massive crossover operator as a bitwise and randomized group-scale recombination method that explores the state space based on population information. The procedure can be described concisely, is computationally efficient, and well grounded within the standard GA framework. Second, by integrating the massive crossover operator into the EVO framework, we derived two EVO variants: (A)~MC-EVO, a first efficient and effective EVO approach leveraging crossover operations; and (B)~UEVO, a baseline that explicitly decorrelates posteriors over latents in the EVO framework. Third, we demonstrated in numerical experiments (by using BSC as elementary generative model) that MC-EVO significantly improves model performances compared to the original EVO version in both natural scene statistics learning and in the downstream task of image denoising.\\

The performance gains achieved by incorporating the shuffling operator into the EVO framework are likely due to enhanced exploration by decorrelating the latent units and the parallel preservation of important latent correlations within the evolutionary loop. Consequently, MC-EVO for BSC yields a significantly enhanced ELBO (\autoref{natim_convergence}A) and a substantially smaller reconstruction error (\autoref{recon_hist}A) compared to previous EVO versions or UEVO. Also, across all evaluated settings, we observe that higher ELBO values co-occur with lower reconstruction error. By further examining the MAP input reconstructions, we can attribute this observation to the fact that MC-EVO develops a finer-grained reconstruction routine (see \autoref{recon_hist}C). This routine requires certain latent units to encode finer details while simultaneously remaining more flexible, which corresponds to more ambiguous GFs, thereby enabling them to account for a wider range of input reconstructions.\\

Building on the improvements demonstrated in this work, future research can apply MC-EVO to a broad range of different models and tasks. EVO has previously been applied to advanced spike-and-slab sparse coding models \cite{drefs2022evolutionary} and latent variable models for exponential family observables \cite{mousavi2023generic}, related approaches have been recently applied to still more intricate models \cite{salwig2026sublinear,salwig2027variational}, and EVO has notably been used to optimize deep generative models with discrete latents \cite{drefs2022direct,boukun2024blind}. Furthermore, MC-EVO as the most competitive EVO version is well suited for any hybrid approaches involving both continuous and discrete latent variables. 
Potential such candidates are gating neurons in deep neural networks (DNNs) including gating (or routing) networks for mixtures of experts (MoE) approaches for DNNs \cite{shazeer2017outrageously}. 
In sparse MoE approaches, {\tt KTop}-routing approaches have recently been related to truncated posteriors for discrete latents \cite{nguyen2025modeling}, which offers a potential why to leverage evolutionary algorithms such as MC-EVO to the training of large scale DNNs.

\bibliographystyle{unsrturl}
\bibliography{ref}

\appendix

\section{Evolutionary hyper-parameters}
\begin{table}[H]
\resizebox{\columnwidth}{!}{%
\fontsize{18}{25}\selectfont
\begin{tabular}{ccccc>{\raggedright\arraybackslash}p{0.6cm}cccc>{\raggedright\arraybackslash}p{0.6cm}cccc}
\hline
\multicolumn{1}{l}{} & \multicolumn{4}{c}{Bars Test}             &                                                         & \multicolumn{4}{c}{Natural scene statistics} &                                                         & \multicolumn{4}{c}{Image denosing}      \\ \cline{2-5} \cline{7-10} \cline{12-15} 
\multicolumn{1}{l}{} & EVO-nc   & EVO-sp   & UEVO  & MC-EVO  &                                                         & EVO-nc    & EVO-sp   & UEVO   & MC-EVO   &                                                         & EVO-nc  & EVO-sp  & UEVO  & MC-EVO  \\ \hline
EA                   & \multicolumn{4}{c}{fitparents-sparseflip} &                                                         & \multicolumn{4}{c}{fitparents-sparseflip}    &                                                         & \multicolumn{4}{c}{fitparents-randflip} \\
$N_p$                 & 5          & 5          & 5     & 5       & \multicolumn{1}{>{\centering\arraybackslash}p{0.6cm}}{} & 10          & 8          & 10     & 10       & \multicolumn{1}{>{\centering\arraybackslash}p{0.6cm}}{} & 10        & 10        & 10    & 10      \\
$N_g$                 & 4          & 3          & 4     & 2       & \multicolumn{1}{>{\centering\arraybackslash}p{0.6cm}}{} & 4           & 4          & 4      & 2        & \multicolumn{1}{>{\centering\arraybackslash}p{0.6cm}}{} & 4         & 4         & 4     & 2       \\
$N_m$                 & 3          & -          & 3     & 3       & \multicolumn{1}{>{\centering\arraybackslash}p{0.6cm}}{} & 5           & -          & 5      & 5        & \multicolumn{1}{>{\centering\arraybackslash}p{0.6cm}}{} & 9         & -         & 9     & 9       \\ \hline
\end{tabular}%
}
\caption{%
Summary of evolutionary parameters used for the four settings in the three numerical experiments presented. $N_p$, $N_g$ and $N_m$ denote number of parents, number of generation and number of times parent genomes are copied in mutation, respectively, ‘sparseflip' stands for sparse bitflip mutation while ‘randflip' stands for random bitflip mutation.. Notably, the number of proposal samples is $M'=N_p \times N_g \times N_m$ for EVO-nc and UEVO, $M'= 2\times N_p \times N_g \times N_m$ for MC-EVO, respectively. For EVO-sp the number of proposal samples is $M'=N_g\times N_p\times(N_p-1)$.
}
\label{hyperparam_evos}
\end{table}
\FloatBarrier

\vspace{2cm}

\section{Bars test}
\label{barstest_results}

\begin{figure}[H]
    \centering
    \includegraphics[width=\textwidth]{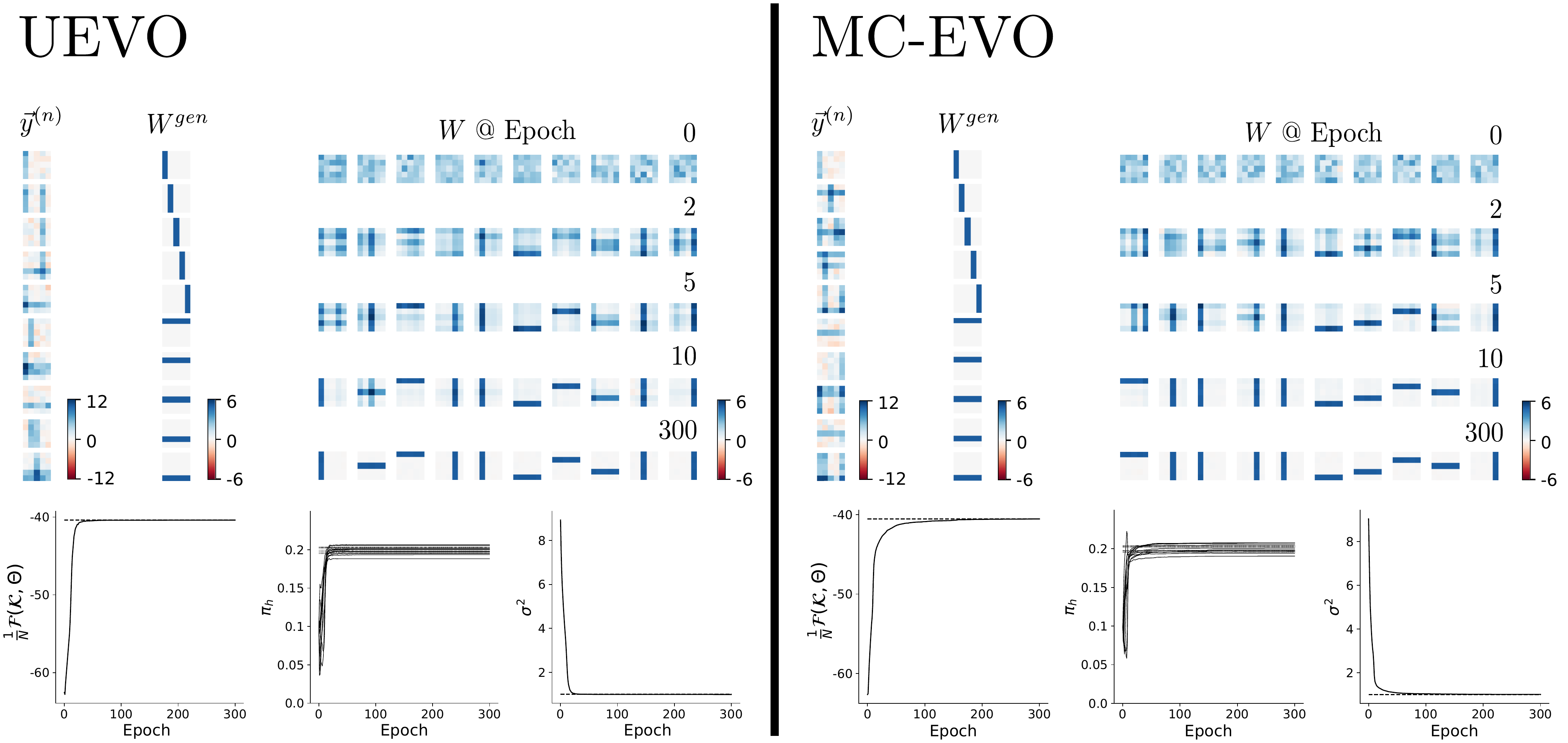}
    \caption{Recovering ground-truth parameters of BSC model on artificial bars data using UEVO (left) and MC-EVO (right).}
    \label{bars_conv}
\end{figure}

\FloatBarrier
\newpage
\section{Full dictionary}
\begin{figure}[H]
    \centering
     \includegraphics[width=\textwidth]{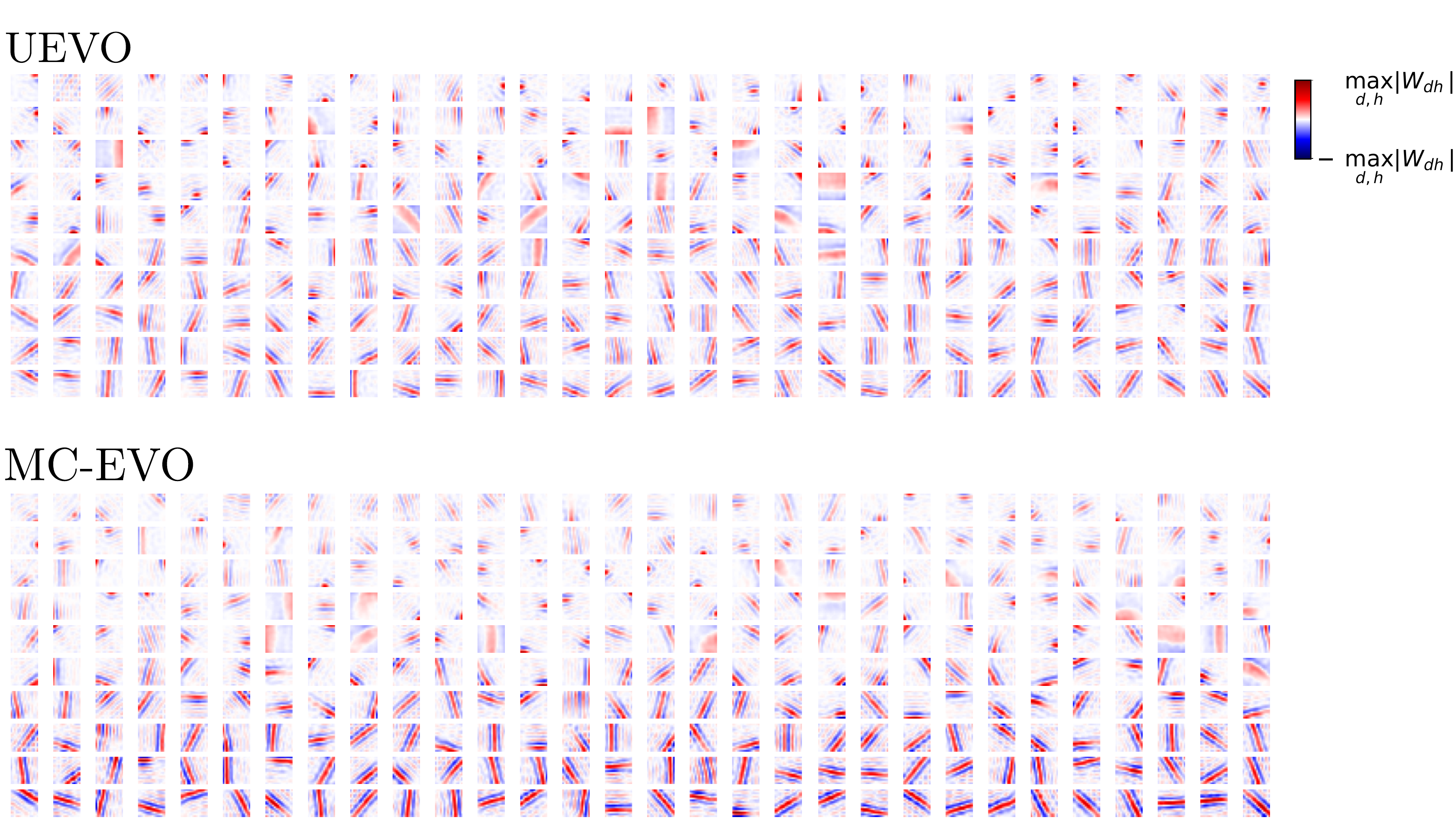}
     \caption{Full dictionaries of generative fields obtained by the UEVO and the MC-EVO for BSC training on natural image patches.}
     \label{dics}
 \end{figure}
\vspace{2cm}

\end{document}